\documentclass[letterpaper]{article} 
\usepackage{aaai2027}  
\usepackage[hyphens]{url}  
\usepackage{graphicx} 
\usepackage{natbib}  
\usepackage{caption} 
\usepackage{algorithm}
\usepackage{algorithmic}

\usepackage{newfloat}
\usepackage{listings}
\DeclareCaptionStyle{ruled}{labelfont=normalfont,labelsep=colon,strut=off} 
\floatstyle{ruled}
\newfloat{listing}{tb}{lst}{}
\floatname{listing}{Listing}

\usepackage{booktabs}
\usepackage{amsmath}
\usepackage{amssymb}
\usepackage{array}

\usepackage{multirow}
\title{ST-DAG: Verified State-Transition DAG for Efficient Agentic Reinforcement Learning Rollouts}
\author{
    Haoyuan Xu\textsuperscript{\rm 1},
    Xinyan Ma\textsuperscript{\rm 1},
    Xiaohan Wang\textsuperscript{\rm 4},
    Chang Li\textsuperscript{\rm 1},
    Rongchuan Mu\textsuperscript{\rm 1},\\
    Jiajun Chai\textsuperscript{\rm 4},
    Wei Lin\textsuperscript{\rm 4},
    Ming Liu\textsuperscript{\rm 1,2,3}\corresponding,
    Bing Qin\textsuperscript{\rm 1,2,3}\corresponding
}

\affiliations{
    \textsuperscript{\rm 1}Harbin Institute of Technology, China \\
    \textsuperscript{\rm 2}Peng Cheng Laboratory, China \\
    \textsuperscript{\rm 3}Suzhou Institute for Advanced Research, Harbin Institute of Technology, China \\
    \textsuperscript{\rm 4}Meituan, China \\
    hyxu@ir.hit.edu.cn, xyma@ir.hit.edu.cn, wangxiaohan17@meituan.com, cli@ir.hit.edu.cn, rcmu@ir.hit.edu.cn, chaijiajun@meituan.com, linwei31@meituan.com, mliu@ir.hit.edu.cn, qinb@ir.hit.edu.cn
}

\begin{document}

\maketitle

\begin{abstract}

Execution of stateful tools across multiple rollouts for the same task is a major serving cost in agentic reinforcement learning (RL). Existing caching methods either restrict reuse to stateless calls or require identical tool-call histories, missing reuse opportunities when different histories reach equivalent tool-relevant states. We present \textbf{ST-DAG}, a tool-serving system that accelerates agentic RL rollouts by organizing sibling rollouts into a shared directed acyclic graph of verified state transitions. For each tool call, ST-DAG reuses a recorded transition only when the current environment satisfies its state conditions. ST-DAG combines directly indexed full-state records with local-state records derived through runtime read/write tracking and merges concurrent requests for the same transition, allowing one execution to serve multiple rollouts. It stores a transition for reuse only after a verification run on an isolated state copy reproduces the tool result and updated state produced by the real execution. Across six benchmarks, ST-DAG achieves tool-serving speedups of up to $\mathbf{3.958\times}$ over no cache and $\mathbf{1.697\times}$ over exact-history caching baseline, with no degradation in RL rewards. Scaling experiments further show that both replay rate and tool-serving speedup increase with the number of sibling rollouts, indicating that ST-DAG delivers greater efficiency gains as rollout generation scales.

\end{abstract}

\begin{figure}[!t]
    \centering
    \includegraphics[width=\columnwidth]{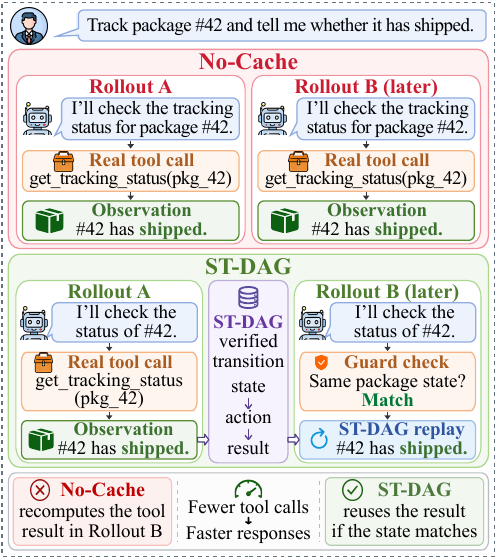}
    \caption{Example of tool reuse in ST-DAG. Rollouts A and B follow different histories but issue the same normalized tool call under matching tool-relevant state conditions. ST-DAG therefore serves Rollout B with the verified result recorded for Rollout A.}
    \label{fig:qdag-example}
\end{figure}

\section{Introduction}
Agentic reinforcement learning (RL) post-training samples multiple trajectories for each task and repeatedly alternates model generation with tool execution. These tools may query databases, update simulator states, manipulate files, or invoke external programs \citep{Xu_2026}. We call the trajectories sampled for the same task \emph{sibling rollouts}. Because model generation often waits for the next tool result, repeated stateful transitions lie on the critical path of a rollout group. Efficient rollout serving must therefore reduce repeated tool work without changing the observations or states that determine subsequent model actions.

Stateful reuse is difficult because a tool call is not determined by its name
and arguments alone. Its observation and update may depend on files, database
rows, working directory, environment variables or metadata. Stateless caching can therefore change both the model-visible result and
future tool behavior. Exact-history caching avoids this failure but is
conservative: different histories may still reach states that are equivalent
for the next action \citep{kumar2026TVCache}.

The appropriate reuse criterion is thus not equality of complete histories, but equivalence of the current state for a particular action. As illustrated in Figure~\ref{fig:qdag-example}, two rollouts can follow different dialogue and tool-call paths and still reach the same reusable transition. However, setting this equivalence requires more than a broader cache key. The system must identify which state values determine the transition, verify that a stored state update reproduces real execution, isolate records across tool-environment versions, and reject calls with unresolved or nondeterministic dependencies.

We introduce ST-DAG, a tool-serving system that represents sibling rollouts as a shared directed acyclic graph of validated state transitions. Each transition record binds a normalized tool call to the state condition under which a particular tool observation and state update are valid. ST-DAG supports two complementary record types. A full-state record uses a backend-certified fingerprint of the complete tool state and provides direct lookup when full-state equality is available. A local-state record uses runtime read/write tracking to retain only the state values and update conditions required by the call, allowing different global states to share a transition when their relevant local state agrees. 

ST-DAG treats real tool execution as the source of truth. On an initial call, it executes the real tool and immediately returns the resulting observation to the rollout. It then submits the state before the call, the real observation, and the state after the call to an isolated background validation task. A local-state record becomes visible to later requests only when the execution reproduces the real observation and its recorded update reconstructs a state equivalent to the real state after the call. Every later reuse rechecks the recorded state conditions and backend version. Unresolved effects, nondeterminism, failed checks, or conflicting outcomes disable reuse and trigger real execution. The DAG further exposes concurrent requests for the same validated transition: one rollout may execute the tool, while the others reuse the resulting record only after checking it against their own states. 

Under explicit assumptions on backend snapshots, dependency tracking, state equivalence, and deterministic tool behavior, these transition-level checks yield a compositional correctness argument: replacing a real call with an applicable record preserves both the model-visible tool observation and the state after the call, and therefore preserves deterministic verifier outputs and rewards. Our experiments confirm this property through zero-mismatch audits. 

\paragraph{Contributions.}
We propose ST-DAG to enable safe and efficient reuse of stateful tool
executions across sibling rollouts. Our main contributions are:

\begin{itemize}
    \item \textit{Action-conditioned state-transition reuse.}
    We formulate stateful tool reuse as equivalence of the state transition
    induced by a particular action, rather than equality of complete
    tool-call histories. This formulation allows rollouts with different
    histories to share a transition when their relevant tool states are
    equivalent.

    \item \textit{Two-level state-transition records with source-transition
    validation.}
    We develop a unified replay mechanism combining full-state
    records indexed by canonical states and local-state records
    derived from runtime read/write tracking. Local-state guards
    and patches characterize action-specific dependencies and
    effects, extending reuse across different global states.

    \item \textit{Correctness analysis and cross-environment evaluation.}
    Under explicit assumptions on canonical state, dependency
    tracking, deterministic tool behavior, backend versioning, and atomic
    replay, we show that replaying an applicable record preserves the
    tool observation and post-state. Across six benchmarks,
    ST-DAG achieves cumulative tool-serving speedups of up to
    $3.958\times$ over No Cache and $1.697\times$ over TVCache, with zero
    observed tool-result mismatch.
    
\end{itemize}

\section{Problem Formulation}
\label{sec:problem}

An agent rollout is a sequence
\[
\tau=(m_0,a_1,o_1,m_1,\ldots,a_L,o_L,m_L,r),
\]
where $L$ is the number of tool calls, $m_t$ denotes the model
output conditioned on the preceding interaction context,
$a_t$ denotes a tool action, $o_t$ denotes the tool result
visible to the model, and $r$ denotes the final reward.
A tool environment backend---the component that stores and updates
tool state---implements the state transition function
\[
F_v(s_t,a_t)=(o_t,s_{t+1}),
\]
where $v$ identifies the tool implementation and backend version.
The state $s_t$ is the complete tool state exposed through the
backend interface. We consider $K$ sibling rollouts that start
from task-equivalent initial states.

Each backend version defines a deterministic canonicalization function
\[
C_v:\mathcal S\rightarrow\mathcal Z_v,
\qquad
s\equiv_v \widetilde{s}
\iff
C_v(s)=C_v(\widetilde{s}).
\]
Here, $\mathcal S$ denotes the tool state space and $\mathcal Z_v$
the space of canonical state representations. The representation
$C_v(s)$ contains all task-visible state covered by the backend
contract. For two states $s,\widetilde{s}\in\mathcal S$ and an
action $a$, let $F_v(s,a)=(o,s^+)$ and
$F_v(\widetilde{s},a)=(\widetilde{o},\widetilde{s}^+)$.
Transition outcome equivalence is defined as
\[
(o,s^+)\doteq_v(\widetilde{o},\widetilde{s}^{+})
\iff
o=\widetilde{o}
\land
s^+\equiv_v\widetilde{s}^{+}.
\]
For every supported deterministic action $a$, the backend contract
requires transition congruence:
\[
s\equiv_v\widetilde{s}
\Longrightarrow
F_v(s,a)\doteq_v F_v(\widetilde{s},a).
\]

Let $o^{\mathcal E}_{i,t}$ and $s^{\mathcal E}_{i,t+1}$ denote the tool
observation and post-state produced at tool step $t$ for rollout $i$
by an execution policy $\mathcal E$. Let $o^{\mathrm{real}}_{i,t}$ and
$s^{\mathrm{real}}_{i,t+1}$ denote the corresponding quantities under
real-tool execution. For each rollout, the two executions share
the initial state, interaction context, agent policy, and
model-sampling randomness.
Policy $\mathcal E$ preserves a rollout when, for every tool step,
\[
o^{\mathcal E}_{i,t}
=
o^{\mathrm{real}}_{i,t},
\qquad
s^{\mathcal E}_{i,t+1}
\equiv_v
s^{\mathrm{real}}_{i,t+1}.
\]
These equivalences preserve the interaction trajectory and the outputs
of deterministic verifiers and reward functions defined over the
model-visible interaction sequence and canonical final state.

Let $T_i^{\mathcal E}$ denote the elapsed time from the start
of a sibling group until rollout $i$ completes, and let
$c_{i,t}^{\mathcal E}$ denote the tool-serving time attributed
to call $(i,t)$. We define the rollout-group completion time
and cumulative tool-serving time as
\[
\begin{aligned}
T_{\mathrm{group}}^{\mathcal E}
&=
\max_{1\le i\le K} T_i^{\mathcal E},\\
T_{\mathrm{tool}}^{\mathcal E}
&=
\sum_{i=1}^{K}\sum_{t=1}^{L_i}
c_{i,t}^{\mathcal E},
\end{aligned}
\]
where $L_i$ is the number of tool calls in rollout $i$.

Our objective is to minimize the expected rollout-group
completion time over task instances and execution randomness
while preserving observation and state equivalence at every
tool step:
\[
\begin{aligned}
\min_{\mathcal E}\quad
&\mathbb{E}\left[T_{\mathrm{group}}^{\mathcal E}\right]\\
\text{s.t.}\quad
&o^{\mathcal E}_{i,t}
=
o^{\mathrm{real}}_{i,t},\\
&s^{\mathcal E}_{i,t+1}
\equiv_v
s^{\mathrm{real}}_{i,t+1},
\end{aligned}
\]
for all $1\le i\le K$ and $1\le t\le L_i$.
For each tool request, the execution policy $\mathcal E$
selects between direct tool execution and replay of an
applicable state-transition record. ST-DAG realizes
state-conditioned transition sharing across sibling rollouts.

\section{ST-DAG Framework}
\label{sec:stdag-framework}

\begin{figure*}[t]
    \centering
    \includegraphics[width=\textwidth]{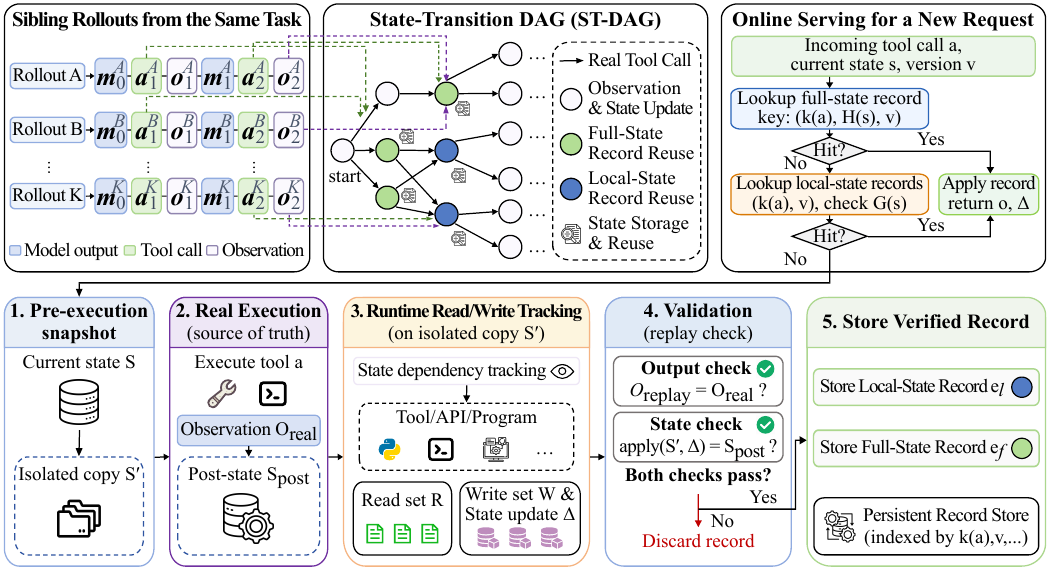}
    \caption{Overview of ST-DAG.
For each tool request, ST-DAG searches full-state and then
local-state records using the action key and backend version.
A full-state hit returns the stored observation and restores
the recorded post-state. A local-state hit returns the stored
observation and applies the recorded patch after checking
its state conditions. On a cache miss, ST-DAG executes the
real tool and immediately returns its observation. A background
task performs tracked execution on an isolated copy of the
pre-state and admits a record after successful validation.
Requests without an applicable record execute the real tool.}
    \label{fig:stdag-system-overview}
\end{figure*}

Each sibling rollout defines an ordered chain of tool calls.
At each tool-execution frontier, ST-DAG collects the next
ready request from every active rollout. Requests at the same
frontier that replay the same stored transition share one
logical transition node; a later replay of the same record
forms a distinct node. Directed edges preserve the tool-call
order of each rollout, connecting each completed request
to its successor. The resulting time-expanded graph is a
DAG because every edge advances to a later frontier.
ST-DAG groups concurrent requests by action key and backend
version, allowing one execution to serve multiple rollouts
whose states satisfy the record's applicability conditions.
The implementation maintains transition indexes and conflict
sets, representing the DAG implicitly without constructing
explicit node and edge tables online.
Figure~\ref{fig:stdag-system-overview} illustrates the
overall workflow.

\subsection{State-Aware Tool Cache}

Let $k(a)$ denote the action key used to index transition
records. For supported deterministic actions under the same
state and backend version, equal action keys must identify
equivalent transitions:
\[
k(a)=k(a')
\Longrightarrow
F_v(s,a)\doteq_v F_v(s,a').
\]
ST-DAG stores two types of validated transition records:
\[
e^F=(k_e,v_e,z_e^-,o_e,\Delta_e^F),
\qquad
e^L=(k_e,v_e,G_e,o_e,\Delta_e^L),
\]
where $k_e$, $v_e$, and $o_e$ denote the recorded action key,
backend version, and tool observation, respectively.
Here, $z_e^-=C_{v_e}(s_e^-)$ is the pre-state of a full-state
record, $G_e$ is the state condition of a local-state record,
and $\Delta_e^F$ and $\Delta_e^L$ are validated post-state
restoration operations.

For request $q=(a,s,v)$, their applicability conditions are
\[
A_F(e^F,q)
\iff
k(a)=k_e
\land v=v_e
\land C_v(s)=z_e^-,
\]
\[
A_L(e^L,q)
\iff
k(a)=k_e
\land v=v_e
\land s\models G_e
\land \operatorname{pre}_{\Delta_e^L}(s).
\]
Here, $s\models G_e$ means that the recorded state conditions
are satisfied, and $\operatorname{pre}_{\Delta_e^L}(s)$ checks
the preconditions of the state patch.
If record $e$ applies, replay returns
\[
\operatorname{Replay}_e(s)
=
\bigl(o_e,\operatorname{Apply}(s,\Delta_e)\bigr).
\]
For a full-state record, $\operatorname{Apply}$ invokes the backend-certified
state restoration $\Delta_e^F$; for a local-state record, it applies the
finite patch $\Delta_e^L$.

Full-state records are indexed by
\[
\bigl(k(a),v,H(C_v(s))\bigr),
\]
where $H$ is a hash function. The digest locates candidate records,
and replay confirms $C_v(s)=z_e^-$. Local-state records are grouped
by $(k(a),v)$ and ordered by $|G_e|$, the number of state conditions;
smaller condition sets are checked first.

Let $P_e=(o_e,\Delta_e^L)$ denote a local record's replay payload.
Within the same $(k,v)$ group, if
\[
G_1\subseteq G_2
\quad\land\quad
P_1=P_2,
\]
then $e_2$ is redundant and is removed. If two records have the same
action key, version, and condition but different payloads,
\[
(k_1,v_1,G_1)=(k_2,v_2,G_2)
\quad\land\quad
P_1\neq P_2,
\]
the condition is marked conflicting and is blocked from replay.
More generally, if multiple applicable records disagree after exact
payload comparison, ST-DAG executes the real tool.

\subsection{Runtime Read/Write Set Tracking}

Local-state records are derived from runtime state accesses rather
than a benchmark-specific list of cacheable tools. On an isolated
copy of state $s$, tracked execution returns
\[
\widehat F_v(s,a)
=
(\widehat o,\widehat s^+,
\mathsf{Read},\mathsf{Write}),
\]
where $\widehat o$ and $\widehat s^+$ denote the resulting
observation and post-state, and $\mathsf{Read}$ and
$\mathsf{Write}$ denote the sets of state cells read and
written during execution.

The candidate state condition and patch are
\[
G
=
\{(x,s[x]):x\in\mathsf{Read}\cup\mathsf{Write}\},
\]
\[
\Delta
=
\{(x,s[x]\rightarrow\widehat s^+[x]):
x\in\mathsf{Write}\}.
\]
Here, $x$ denotes a state cell and $s[x]$ its value in state
$s$. Every written cell is checked against its recorded
pre-state value before the patch is applied. A read-only
record has $\mathsf{Write}=\varnothing$ and
$\Delta=\varnothing$. Creation and deletion are represented
by an absence marker $\bot$.

For Python tools, tracking follows supported state-access helpers.
For container tools, it records task-visible file-system reads
and writes while excluding tracker-created paths. Remote mutable
state, time, randomness, process identity, unresolved native
calls, broad shell effects, and incomplete file-system tracking
are excluded from local-state record creation.

Local-state replay relies on the backend dependency contract:
\[
A_L(e^L,q)
\Longrightarrow
F_v(s,a)
\doteq_v
\operatorname{Replay}_{e^L}(s).
\]
The contract requires the recorded state conditions to determine
the tool observation and the canonical post-state produced
by replay.

\subsection{Replay Validation}

If no stored record applies, ST-DAG first executes the real tool:
\[
(o_{\mathrm{real}},s_{\mathrm{post}})
=
F_v(s_{\mathrm{pre}},a),
\]
and immediately returns $o_{\mathrm{real}}$ to the rollout.
A background task then performs tracked execution on
an isolated copy of $s_{\mathrm{pre}}$.

A local-state record is admitted only when tracked execution
completes successfully and the following conditions hold:
\[
\widehat o=o_{\mathrm{real}},
\qquad
\widehat s^+\equiv_v s_{\mathrm{post}},
\]
\[
\operatorname{Apply}(s_{\mathrm{pre}},\Delta)
\equiv_v s_{\mathrm{post}}.
\]
The first equality checks the tool observation, while the
next two conditions verify that tracked execution reproduces
the real post-state and that the extracted patch reconstructs
an equivalent post-state.

These checks validate the record on its source transition.
Reuse on another state requires the local applicability
condition and the backend dependency contract defined above.

A full-state record is constructed from
\[
C_v(s_{\mathrm{pre}}),\qquad
o_{\mathrm{real}},\qquad
C_v(s_{\mathrm{post}}),
\]
together with a backend-certified restoration operation
$\Delta^F$ satisfying
\[
C_v(s)=C_v(s_{\mathrm{pre}})
\Longrightarrow
\operatorname{Apply}(s,\Delta^F)
\equiv_v s_{\mathrm{post}}.
\]
If the same full-state key later produces a different
observation or canonical post-state, the stored record
is removed and the key is marked as conflicting.

\begin{algorithm}[t]
\caption{State-aware tool replay}
\label{alg:stdag}
\begin{algorithmic}[1]
\REQUIRE action $a$, state $s$, backend version $v$
\STATE $k\leftarrow k(a)$
\IF{an applicable full-state record exists}
    \STATE return its observation and restore its post-state
\ELSIF{an applicable local-state record exists}
    \STATE return its observation and apply its state patch
\ELSE
    \STATE $s_{\mathrm{pre}}\leftarrow\operatorname{copy\_state}(s)$
    \STATE $(o,s_{\mathrm{post}})
        \leftarrow\operatorname{execute\_real}(a,s)$
    \STATE enqueue background tracking and validation with
    $(s_{\mathrm{pre}},a,o,s_{\mathrm{post}})$
    using an isolated copy of $s_{\mathrm{pre}}$
    \STATE return $o$ to the rollout
\ENDIF
\end{algorithmic}
\end{algorithm}

\subsection{Complexity and Serving Time}

After $C_v(s)$ and its digest are available, a full-state
index probe has expected $O(1)$ cost; canonicalization and
exact equality comparison have backend-dependent costs.
If a local bucket contains $b$ records and each condition
checks at most $g$ state values, local lookup costs $O(bg)$
in the worst case.

Let $n$ denote the number of requests served by one leader
execution, including the leader itself. Let $c_{\mathrm{exec}}$
denote the cost of real tool execution, $c_{\mathrm{replay}}$
the cost of replay, and $c_{\mathrm{overhead}}$ the additional
cost of leader validation and follower applicability checks.
Relative to executing these $n$ requests independently,
the cumulative tool-serving time saved is
\[
\Gamma_{\mathrm{tool}}(n)
=
(n-1)(c_{\mathrm{exec}}-c_{\mathrm{replay}})
-c_{\mathrm{overhead}}.
\]
Sharing reduces cumulative tool-serving time when
\[
(n-1)(c_{\mathrm{exec}}-c_{\mathrm{replay}})
>
c_{\mathrm{overhead}}.
\]
The resulting change in rollout-group completion time also
depends on worker availability, follower waiting, and overlap
between execution and validation.

\section{Experiments}
\label{sec:experiments}

\subsection{Experimental Setup}

We evaluate ST-DAG across six benchmarks in terms of rollout-group
completion time, cumulative tool-serving time, replay rate, and
preservation of tool observations and states. We also examine
online RL training, the contribution of each record type, and scaling
with the number of sibling rollouts.

The same ST-DAG executor and transition store are used across benchmarks,
with benchmark-specific state backends. The executor
implements lookup, real execution, record verification and state restoration. We compare ST-DAG with No Cache, which executes every tool
request independently, and the official implementation of
TVCache, which reuses tool executions based on matching
tool-call histories. All serving comparisons use the same
tasks, tool-call sequences, sibling counts, backends, worker
counts, and timing boundaries, with each method running in
an isolated mutable environment. We measure efficiency at
three levels: rollout-group completion time, cumulative
tool-serving time, and end-to-end GRPO training time. All experiments run on a server with 8 NVIDIA H20 GPUs
(141\,GB), 96 CPU cores, and 320\,GB RAM.

Table~\ref{tab:experiment-setting} summarizes the evaluation workloads.
The main experiments use $K=8$ sibling rollouts.
We employ three models from the Qwen3 family
\citep{qwen2025technicalreport}.
Qwen3-8B-FC is used for BFCLv3 MultiTurn \citep{patil2025bfcl}
and $\tau^2$-Bench \citep{barres2025tau2}, including the
BFCLv3 scaling and ablation experiments.
We use Qwen3-4B-Instruct for GRPO generation on
BrowseComp-Plus \citep{chen2026browsecompplus},
SkyRL-SQL \citep{liu2025skyrlsql}, and
AppWorld \citep{trivedi2024appworld}.
Terminal-Bench \citep{terminalbench2026}
uses Qwen3-Coder-30B-A3B.

\begin{table}[t]
\centering
\small
\begin{tabular*}{\columnwidth}{@{\extracolsep{\fill}}l c c l@{}}
\toprule
Benchmark & Tasks & $K$ & Agent Model \\
\midrule
BFCLv3 MultiTurn & 600 & 8 & Qwen3-8B-FC \\
$\tau^2$-Bench & 278 & 8 & Qwen3-8B-FC \\
Terminal-Bench(med) & 89 & 8 & Qwen3-Coder-30B-A3B \\
BrowseComp-Plus & 830 & 8 & Qwen3-4B-Instruct \\
SkyRL-SQL & 1,034 & 8 & Qwen3-4B-Instruct \\
AppWorld & 585 & 8 & Qwen3-4B-Instruct \\
\bottomrule
\end{tabular*}
\caption{Evaluation workloads.}
\label{tab:experiment-setting}
\end{table}

\subsection{Main Results}

\begin{table*}[t]
\centering
\small
\setlength{\tabcolsep}{2.0pt}
\begin{tabular*}{\textwidth}{@{\extracolsep{\fill}}llrrrr@{}}
\toprule
Benchmark & Method
& Replay Rate $\uparrow$
& Fresh Exec. $\downarrow$
& Mean Group Time (s) $\downarrow$
& Mis. $\downarrow$ \\
\midrule
\multirow{3}{*}{Terminal-Bench (medium)}
& No Cache & 0.0\% & 480 & 92.612 & -- \\
& TVCache & 28.3\% & 344 & 88.040 & 0 \\
& \textbf{ST-DAG}
& \textbf{46.4\%} & \textbf{257}
& \textbf{80.733} & \textbf{0} \\

\midrule

\multirow{3}{*}{BFCLv3 MultiTurn}
& No Cache & 0.0\% & 756 & 43.438 & -- \\
& TVCache & 33.1\% & 505 & 32.454 & 0 \\
& \textbf{ST-DAG}
& \textbf{38.1\%} & \textbf{468}
& \textbf{29.079} & \textbf{0} \\

\midrule

\multirow{3}{*}{AppWorld}
& No Cache & 0.0\% & 10,980 & 57.212 & -- \\
& TVCache & 18.6\% & 8,940 & 47.993 & 0 \\
& \textbf{ST-DAG}
& \textbf{31.3\%} & \textbf{7,543}
& \textbf{41.408} & \textbf{0} \\
\bottomrule
\end{tabular*}
\caption{Rollout-group results with $K=8$. Mean Group Time
includes model generation and tool interaction. Fresh Exec.\
counts independent real-tool executions. Mis.\ denotes
tool-observation mismatches.}
\label{tab:paired-frozen-makespan}
\end{table*}

\paragraph{Rollout-group completion time.}
Table~\ref{tab:paired-frozen-makespan} shows that ST-DAG reduces mean rollout-group completion time by 8.3\%, 10.4\%, and 13.7\% over TVCache on Terminal-Bench, BFCLv3 MultiTurn, and AppWorld, respectively. ST-DAG also achieves the highest replay rate and the fewest fresh executions across all three workloads.

\paragraph{Cumulative tool-serving time.}
Table~\ref{tab:main-tool-results} reports cumulative
tool-serving time, including real execution, replay,
state snapshotting, record lookup, dependency tracking,
and background validation. Across six benchmarks, ST-DAG
achieves speedups of $1.142\times$--$1.697\times$ over
TVCache and $1.308\times$--$3.958\times$ over No Cache,
with replay-rate improvements of 1.87--47.02 percentage
points over TVCache.

\begin{table*}[t]
\centering
\small
\setlength{\tabcolsep}{2.0pt}
\begin{tabular*}{\textwidth}{
@{\extracolsep{\fill}}
l *{8}{c}
@{}}
\toprule
\multirow{2}{*}{Benchmark} &
\multicolumn{3}{c}{Tool-Serving Time (s) $\downarrow$} &
\multicolumn{2}{c}{Replay Rate (\%) $\uparrow$} &
\multicolumn{2}{c}{ST-DAG Speedup} &
\multirow{2}{*}{Mis.} \\
\cmidrule(lr){2-4}
\cmidrule(lr){5-6}
\cmidrule(lr){7-8}
& NC & TV & \textbf{ST}
& TV & \textbf{ST}
& vs.\ NC & vs.\ TV & \\
\midrule
BFCLv3 MultiTurn (avg.)
& 154.922 & 72.038 & \textbf{42.438}
& 33.14 & \textbf{38.08}
& \textbf{3.651$\times$} & \textbf{1.697$\times$}
& \textbf{0} \\

$\tau^2$-Bench (avg.)
& 42.204 & 40.416 & \textbf{24.507}
& 11.16 & \textbf{58.18}
& \textbf{1.722$\times$} & \textbf{1.649$\times$}
& \textbf{0} \\

Terminal-Bench (medium)
& 128.719 & 62.384 & \textbf{40.898}
& 28.26 & \textbf{46.43}
& \textbf{3.147$\times$} & \textbf{1.525$\times$}
& \textbf{0} \\

BrowseComp-Plus
& 11678.213 & 6149.874 & \textbf{4846.237}
& 39.70 & \textbf{42.20}
& \textbf{2.410$\times$} & \textbf{1.269$\times$}
& \textbf{0} \\

SkyRL-SQL
& 310.379 & 89.935 & \textbf{78.409}
& 46.18 & \textbf{48.05}
& \textbf{3.958$\times$} & \textbf{1.147$\times$}
& \textbf{0} \\

AppWorld
& 1820.738 & 1589.557 & \textbf{1391.928}
& 18.58 & \textbf{31.30}
& \textbf{1.308$\times$} & \textbf{1.142$\times$}
& \textbf{0} \\
\bottomrule
\end{tabular*}
\caption{Tool-serving results across six benchmarks.
NC, TV, and ST denote No Cache, TVCache, and ST-DAG.
Replay rate is the fraction of requests avoiding independent
real-tool execution. Mis.\ denotes tool-observation
mismatches under ST-DAG.}
\label{tab:main-tool-results}
\end{table*}

\begin{figure}[htbp]
    \centering
    \includegraphics[width=\linewidth]
    {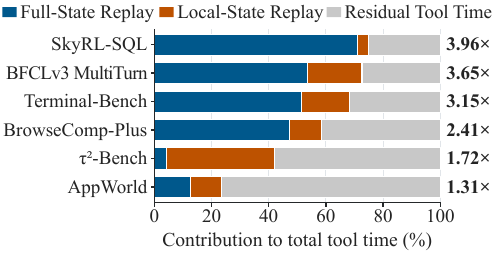}
    \caption{Tool-time decomposition.
    Each bar partitions No-Cache total tool time into time removed by
    full-state replay, time removed by local-state replay, and residual
    tool time under ST-DAG. Labels report ST-DAG speedup over No Cache.}
    \label{fig:tool-time-decomposition}
\end{figure}

\paragraph{Workload-dependent behavior.}
Figure~\ref{fig:tool-time-decomposition} separates the tool-time reduction
attributed to full-state and local-state replay. Full-state replay accounts
for most of the reduction on SkyRL-SQL, BFCLv3, Terminal-Bench, and
BrowseComp-Plus, whereas local-state replay is dominant on $\tau^2$-Bench
and remains important on AppWorld. These differences explain why replay
coverage and time reduction do not increase proportionally across
workloads: the value of a replay also depends on which tool calls it avoids.

\begin{figure}[t]
    \centering
    \includegraphics[width=1\linewidth]{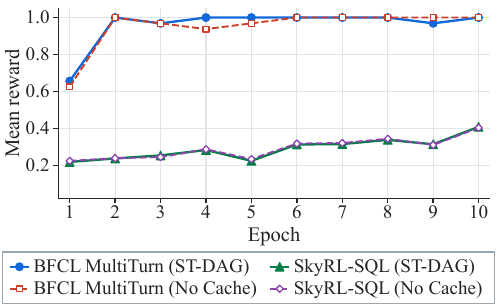}
    \caption{Mean training reward across epochs on BFCLv3
MultiTurn and SkyRL-SQL.}
    \label{fig:mean-reward-epoch}
\end{figure}

\paragraph{Observation and state preservation.}
Table~\ref{tab:main-tool-results} reports zero observation
mismatches across all six workloads. These workloads span
structured tool and application states (BFCLv3, $\tau^2$-Bench,
and AppWorld), container workspaces (Terminal-Bench),
document retrieval (BrowseComp-Plus), and SQL databases
(SkyRL-SQL).

\subsection{Training Dynamics}

We conduct online GRPO training with the same task subset,
model, sibling count, and training schedule across methods.
Figure~\ref{fig:mean-reward-epoch} shows that ST-DAG and
No Cache follow similar reward trajectories on BFCLv3 MultiTurn
and SkyRL-SQL. It tests whether replacing real tool executions with verified replay changes the optimization trajectory. 

\begin{figure}[t]
    \centering
    \includegraphics[width=1\linewidth]{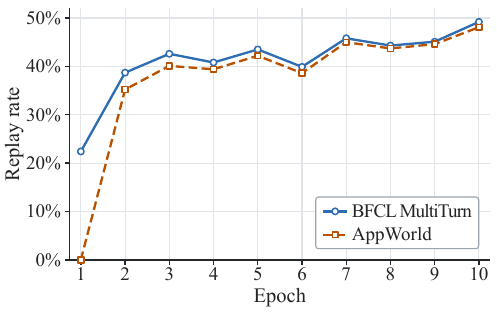}
    \caption{Replay rate across training epochs on BFCLv3
MultiTurn and AppWorld.}
    \label{fig:replay-rate-epoch}
\end{figure}

Figure~\ref{fig:replay-rate-epoch} shows an overall increase
in replay rate during training on BFCLv3 MultiTurn and AppWorld,
reaching nearly 50\% on both benchmarks after ten epochs.

\paragraph{End-to-end training efficiency.}
On 100 sampled medium and hard Terminal-Bench tasks, we measure
end-to-end GRPO training time, including model generation,
tool interaction, reward evaluation, and optimizer updates.
ST-DAG achieves mean and median training-time ratios of
0.93 and 0.89 relative to TVCache, and 0.91 and 0.86
relative to No Cache, respectively.

\subsection{Ablation Study}

Table~\ref{tab:stdag-ablation} shows that both full-state and
local-state records contribute to replay coverage and tool-serving
efficiency on BFCLv3 MultiTurn. Adding local-state records to
full-state replay reduces tool time by 28.0\% and increases
the replay rate by 14.93 percentage points. On medium and hard
Terminal-Bench tasks, removing local-state records increases
wall-clock time by 16\%.

\begin{table}[t]
\centering
\small
\setlength{\tabcolsep}{2.8pt}
\begin{tabular*}{\columnwidth}{
@{\extracolsep{\fill}}
l r r r c
@{}}
\toprule
Variant & Tool Time (s) & Speedup & Replay & Mis. \\
\midrule
\textbf{Full ST-DAG}
& \textbf{129.897}
& \textbf{2.131$\times$}
& \textbf{41.20\%}
& \textbf{0} \\

w/o Full-State Record
& 223.151
& 1.252$\times$
& 13.85\%
& 0 \\

w/o Local-State Record
& 180.408
& 1.559$\times$
& 26.27\%
& 0 \\
\bottomrule
\end{tabular*}
\caption{Ablation study on BFCLv3 MultiTurn. Each speedup is measured
against the corresponding No Cache run.}
\label{tab:stdag-ablation}
\end{table}

\subsection{Scaling with the Number of Siblings}

As shown in Table~\ref{tab:k-scaling}, increasing the number
of sibling rollouts from 4 to 32 raises the replay rate from
28.11\% to 55.59\% and tool-serving speedup from $1.625\times$
to $3.067\times$ on BFCLv3 MultiTurn. Larger rollout groups
provide more opportunities for sharing state transitions.

\begin{table}[t]
\centering
\small
\setlength{\tabcolsep}{4.0pt}
\begin{tabular*}{\columnwidth}{
@{\extracolsep{\fill}}
c c c c
@{}}
\toprule
$K$ & Replay Rate & Tool Speedup & Mis. \\
\midrule
4
& 28.11\%
& 1.625$\times$
& 0 \\

8
& 40.99\%
& 2.099$\times$
& 0 \\

16
& 49.83\%
& 2.614$\times$
& 0 \\

32
& \textbf{55.59\%}
& \textbf{3.067$\times$}
& \textbf{0} \\
\bottomrule
\end{tabular*}
\caption{Scaling with sibling count on BFCLv3 MultiTurn.}
\label{tab:k-scaling}
\end{table}

\section{Discussion}
\paragraph{Why does state-based reuse fit agentic RL?}
Agentic RL produces sibling attempts for the same task, which
often share entity identifiers, sandbox schemas, and repeated
tool reads while diverging through exploratory actions and
local writes. Our method preserves the execution order of
each rollout while enabling transition sharing across
equivalent tool-relevant states. The increasing replay rate with
$K$ in Table~\ref{tab:k-scaling} demonstrates how reuse
opportunities expand with rollout scale. By exploiting these
opportunities at the tool-serving layer, our method retains the
original RL objective and optimization procedure.

\paragraph{What determines the efficiency of state-based reuse?}
The efficiency of ST-DAG depends on replay frequency, tool
execution cost, and state-matching overhead. The end-to-end
GRPO results illustrate how tool-serving speedups translate
into overall training efficiency, which also depends on model
generation and optimization costs. Index lookup remains nearly
constant across the tested record-store sizes, while state
fingerprinting becomes more expensive with larger states.
Local-state records further extend reuse across environments
that differ in action-irrelevant state.

\paragraph{How can state-based reuse be extended?}
Future work could extend state tracking and restoration
to a wider range of shell operations, database transactions,
and remote APIs, thereby increasing replay coverage.
Another direction is to selectively construct transition
records based on tool execution costs and observed reuse
frequencies, further improving tool-serving efficiency.

\section{Related Work}
\paragraph{Tool-use agents and benchmarks.}
ReAct, Toolformer, API-Bank, ToolBench, ToolSandbox, BFCL, $\tau^2$-Bench, and Terminal-Bench study how language models use external tools and stateful environments \citep{yao2023react,schick2023toolformer,li2023apibank,qin2024toolllm,lu2025toolsandbox,patil2025bfcl,barres2025tau2,terminalbench2026}. ST-DAG does not propose a new agent policy or benchmark. It accelerates the repeated execution substrate used when these environments appear inside rollout groups.

\paragraph{Tool caching.}
ToolCaching learns admission and eviction policies from
semantic and systems features \citep{zhai2026toolcaching}. TVCache instead represents mutable state through complete tool-call history and reuses a result when the history key matches \citep{kumar2026TVCache}. ST-DAG addresses a different correctness question: whether the current state satisfies a previously validated transition condition, including the preconditions of a deterministic local state update. This condition permits reuse across different histories while retaining an explicit observation and post-state check.


\paragraph{Speculation and scheduling.}
Speculative tool execution and rollout orchestration reduce latency by predicting future calls, overlapping independent work, or scheduling correlated rollouts \citep{sui2026paste,song2026bpaste,qin2025seer,zhang2026heddle}. These techniques do not by themselves establish that a mutable tool transition can be reused across different histories. ST-DAG is complementary because its contribution is the state condition under which one validated execution can replace another.

\paragraph{Agentic RL algorithms.}
PPO, GRPO, and related RL infrastructure define how rollout rewards update model parameters \citep{schulman2017ppo,shao2024deepseekmath,sheng2024verl}. ST-DAG does not change this objective. It preserves the model-visible interaction sequences consumed by these algorithms and reports tool-serving efficiency together with observation, state, verifier, and reward equality.

\section{Conclusion}
ST-DAG treats stateful tool reuse for agentic RL as a verified state-transition problem. Full-history caching is safe but conservative, while stateless caching is unsafe. ST-DAG reuses a result only when a normalized tool call and the current tool state satisfy a validated transition record, including any required local state update. The method preserves model-visible interaction sequences and rewards while reducing wall-clock time on structured rollout groups.

\section*{Acknowledgments}
The research in this article is supported by the National Natural Science Foundation of China (U22B2059, 62276083), Key Research and Development Program of Heilongjiang Province (2024ZX01A05) , Suzhou Municipal Key Technology R\&D Project / Suzhou Municipal Key Core Technology Project (SYG2025069).

\bibliography{references}

@inproceedings{yao2023react,
    title={ReAct: Synergizing Reasoning and Acting in Language Models},
    author={Shunyu Yao and Jeffrey Zhao and Dian Yu and Nan Du and Izhak Shafran and Karthik R Narasimhan and Yuan Cao},
    booktitle={The Eleventh International Conference on Learning Representations },
    year={2023},
    url={https://openreview.net/forum?id=WE_vluYUL-X}
}

@inproceedings{schick2023toolformer,
title={Toolformer: Language Models Can Teach Themselves to Use Tools},
author={Timo Schick and Jane Dwivedi-Yu and Roberto Dessi and Roberta Raileanu and Maria Lomeli and Eric Hambro and Luke Zettlemoyer and Nicola Cancedda and Thomas Scialom},
booktitle={Thirty-seventh Conference on Neural Information Processing Systems},
year={2023},
url={https://openreview.net/forum?id=Yacmpz84TH}
}

@inproceedings{li2023apibank,
    title = "{API}-Bank: A Comprehensive Benchmark for Tool-Augmented {LLM}s",
    author = "Li, Minghao  and
      Zhao, Yingxiu  and
      Yu, Bowen  and
      Song, Feifan  and
      Li, Hangyu  and
      Yu, Haiyang  and
      Li, Zhoujun  and
      Huang, Fei  and
      Li, Yongbin",
    editor = "Bouamor, Houda  and
      Pino, Juan  and
      Bali, Kalika",
    booktitle = "Proceedings of the 2023 Conference on Empirical Methods in Natural Language Processing",
    month = dec,
    year = "2023",
    address = "Singapore",
    publisher = "Association for Computational Linguistics",
    url = "https://aclanthology.org/2023.emnlp-main.187/",
    doi = "10.18653/v1/2023.emnlp-main.187",
    pages = "3102--3116"
}

@inproceedings{qin2024toolllm,
    title={Tool{LLM}: Facilitating Large Language Models to Master 16000+ Real-world {API}s},
    author={Yujia Qin and Shihao Liang and Yining Ye and Kunlun Zhu and Lan Yan and Yaxi Lu and Yankai Lin and Xin Cong and Xiangru Tang and Bill Qian and Sihan Zhao and Lauren Hong and Runchu Tian and Ruobing Xie and Jie Zhou and Mark Gerstein and dahai li and Zhiyuan Liu and Maosong Sun},
    booktitle={The Twelfth International Conference on Learning Representations},
    year={2024},
    url={https://openreview.net/forum?id=dHng2O0Jjr}
}

@inproceedings{lu2025toolsandbox,
    title = "{T}ool{S}andbox: A Stateful, Conversational, Interactive Evaluation Benchmark for {LLM} Tool Use Capabilities",
    author = "Lu, Jiarui  and
      Holleis, Thomas  and
      Zhang, Yizhe  and
      Aumayer, Bernhard  and
      Nan, Feng  and
      Bai, Haoping  and
      Ma, Shuang  and
      Ma, Shen  and
      Li, Mengyu  and
      Yin, Guoli  and
      Wang, Zirui  and
      Pang, Ruoming",
    editor = "Chiruzzo, Luis  and
      Ritter, Alan  and
      Wang, Lu",
    booktitle = "Findings of the {A}ssociation for {C}omputational {L}inguistics: {NAACL} 2025",
    month = apr,
    year = "2025",
    address = "Albuquerque, New Mexico",
    publisher = "Association for Computational Linguistics",
    url = "https://aclanthology.org/2025.findings-naacl.65/",
    doi = "10.18653/v1/2025.findings-naacl.65",
    pages = "1160--1183",
    ISBN = "979-8-89176-195-7"
}

@inproceedings{barres2025tau2,
  title     = {{$\tau^2$-Bench}: Evaluating Conversational Agents in a Dual-Control Environment},
  author    = {Barres, Victor and Dong, Honghua and Ray, Soham and Si, Xujie and Narasimhan, Karthik R},
  booktitle = {Proceedings of the 43rd International Conference on Machine Learning},
  pages     = {6736--6782},
  year      = {2026},
  editor    = {Zhang, Tong and Dudik, Miroslav and Jaggi, Martin and Agarwal, Alekh and Li, Sharon and Schuurmans, Dale and Zhu, Jerry and Berkenkamp, Felix and Dong, Hanze and Bietti, Alberto},
  volume    = {306},
  series    = {Proceedings of Machine Learning Research},
  month     = {06--11 Jul},
  publisher = {PMLR},
  url       = {https://proceedings.mlr.press/v306/barres26a.html}
}

@inproceedings{patil2025bfcl,
  title = 	 {The Berkeley Function Calling Leaderboard ({BFCL}): From Tool Use to Agentic Evaluation of Large Language Models},
  author =       {Patil, Shishir G and Mao, Huanzhi and Yan, Fanjia and Ji, Charlie Cheng-Jie and Suresh, Vishnu and Stoica, Ion and Gonzalez, Joseph E.},
  booktitle = 	 {Proceedings of the 42nd International Conference on Machine Learning},
  pages = 	 {48371--48392},
  year = 	 {2025},
  editor = 	 {Singh, Aarti and Fazel, Maryam and Hsu, Daniel and Lacoste-Julien, Simon and Berkenkamp, Felix and Maharaj, Tegan and Wagstaff, Kiri and Zhu, Jerry},
  volume = 	 {267},
  series = 	 {Proceedings of Machine Learning Research},
  month = 	 {13--19 Jul},
  publisher =    {PMLR},
  url = 	 {https://proceedings.mlr.press/v267/patil25a.html},
}

@inproceedings{
terminalbench2026,
title={Terminal-Bench: Benchmarking Agents on Hard, Realistic Tasks in Command Line Interfaces},
author={Mike A Merrill and Alexander Glenn Shaw and Nicholas Carlini and Boxuan Li and Harsh Raj and Ivan Bercovich and Lin Shi and Jeong Yeon Shin and Thomas Walshe and E. Kelly Buchanan and Junhong Shen and Guanghao Ye and Haowei Lin and Jason Poulos and Maoyu Wang and Marianna Nezhurina and Di Lu and Orfeas Menis Mastromichalakis and Zhiwei Xu and Zizhao Chen and Yue Liu and Robert Zhang and Leon Liangyu Chen and Anurag Kashyap and Jan-Lucas Uslu and Jeffrey Li and Jianbo Wu and Minghao Yan and Song Bian and Vedang Sharma and Ke Sun and Steven Dillmann and Akshay Anand and Andrew Lanpouthakoun and Bardia Koopah and Changran Hu and Etash Kumar Guha and Gabriel H. S. Dreiman and Jiacheng Zhu and Karl Krauth and Li Zhong and Niklas Muennighoff and Robert Kwesi Amanfu and Shangyin Tan and Shreyas Pimpalgaonkar and Tushar Aggarwal and Xiangning Lin and Xin Lan and Xuandong Zhao and Yiqing Liang and Yuanli Wang and Zilong Wang and Changzhi Zhou and David Heineman and Hange Liu and Harsh Trivedi and John Yang and Junhong Lin and Manish Shetty and Michael Yang and Nabil Omi and Negin Raoof and Shanda Li and Terry Yue Zhuo and Wuwei Lin and Yiwei Dai and Yuxin Wang and Wenhao Chai and Shang Zhou and Dariush Wahdany and Ziyu She and Jiaming Hu and Zhikang Dong and Yuxuan Zhu and Sasha Cui and Ahson Saiyed and Arinbj{\"o}rn Kolbeinsson and Christopher Michael Rytting and Ryan Marten and Yixin Wang and Jenia Jitsev and Alex Dimakis and Andy Konwinski and Ludwig Schmidt},
booktitle={The Fourteenth International Conference on Learning Representations},
year={2026},
url={https://openreview.net/forum?id=a7Qa4CcHak}
}

@inproceedings{kumar2026TVCache,
  title = 	 {Tvcache: A Tool-Value Cache for Post-Training {LLM} Agents},
  author =       {Kumar, Abhishek Vijaya and Kataria, Bhaskar and Oh, Byungsoo and Manzoor, Emaad and Singh, Rachee},
  booktitle = 	 {Proceedings of the 43rd International Conference on Machine Learning},
  pages = 	 {61539--61558},
  year = 	 {2026},
  editor = 	 {Zhang, Tong and Dudik, Miroslav and Jaggi, Martin and Agarwal, Alekh and Li, Sharon and Schuurmans, Dale and Zhu, Jerry and Berkenkamp, Felix and Dong, Hanze and Bietti, Alberto},
  volume = 	 {306},
  series = 	 {Proceedings of Machine Learning Research},
  month = 	 {06--11 Jul},
  publisher =    {PMLR},
  url = 	 {https://proceedings.mlr.press/v306/kumar26d.html},
}

@misc{schulman2017ppo,
  title={Proximal Policy Optimization Algorithms}, 
  author={John Schulman and Filip Wolski and Prafulla Dhariwal and Alec Radford and Oleg Klimov},
  year={2017},
  eprint={1707.06347},
  archivePrefix={arXiv},
  primaryClass={cs.LG},
  url={https://arxiv.org/abs/1707.06347}, 
}

@misc{shao2024deepseekmath,
  title={DeepSeekMath: Pushing the Limits of Mathematical Reasoning in Open Language Models}, 
  author={Zhihong Shao and Peiyi Wang and Qihao Zhu and Runxin Xu and Junxiao Song and Xiao Bi and Haowei Zhang and Mingchuan Zhang and Y. K. Li and Y. Wu and Daya Guo},
  year={2024},
  eprint={2402.03300},
  archivePrefix={arXiv},
  primaryClass={cs.CL},
  url={https://arxiv.org/abs/2402.03300}, 
}

@inproceedings{sheng2024verl,
    author = {Sheng, Guangming and Zhang, Chi and Ye, Zilingfeng and Wu, Xibin and Zhang, Wang and Zhang, Ru and Peng, Yanghua and Lin, Haibin and Wu, Chuan},
    title = {HybridFlow: A Flexible and Efficient RLHF Framework},
    year = {2025},
    isbn = {9798400711961},
    publisher = {Association for Computing Machinery},
    address = {New York, NY, USA},
    url = {https://doi.org/10.1145/3689031.3696075},
    doi = {10.1145/3689031.3696075},
    booktitle = {Proceedings of the Twentieth European Conference on Computer Systems},
    pages = {1279–1297},
    numpages = {19},
    location = {Rotterdam, Netherlands},
    series = {EuroSys '25}
}

@misc{sui2026paste,
  title={Parallelizing Tool Execution and LLM Generation for Low-Latency Agent Serving}, 
  author={Yifan Sui and Han Zhao and Rui Ma and Zhiyuan He and Hao Wang and Jianxun Li and Kaiqiang Xu and Kai Chen and Yuqing Yang},
  year={2026},
  eprint={2603.18897},
  archivePrefix={arXiv},
  primaryClass={cs.DC},
  url={https://arxiv.org/abs/2603.18897}, 
}

@misc{song2026bpaste,
  title={B-PASTE: Beam-Aware Pattern-Guided Speculative Execution for Resource-Constrained LLM Agents}, 
  author={Yanfei Song},
  year={2026},
  eprint={2604.16469},
  archivePrefix={arXiv},
  primaryClass={cs.DC},
  url={https://arxiv.org/abs/2604.16469}, 
}

@inproceedings {qin2025seer,
author = {Ruoyu Qin and Weiran He and Weixiao Huang and Yangkun Zhang and Yikai Zhao and Bo Pang and Xinran Xu and Yingdi Shan and Yongwei Wu and Mingxing Zhang},
title = {Seer: Online Context Learning for Fast Synchronous {LLM} Reinforcement Learning},
booktitle = {20th USENIX Symposium on Operating Systems Design and Implementation (OSDI 26)},
year = {2026},
isbn = {978-1-939133-55-7},
address = {Seattle, WA},
pages = {883--901},
url = {https://www.usenix.org/conference/osdi26/presentation/qin},
publisher = {USENIX Association},
month = jul
}

@misc{zhang2026heddle,
  title={Heddle: A Distributed Orchestration System for Agentic RL Rollout}, 
  author={Zili Zhang and Yinmin Zhong and Chengxu Yang and Chao Jin and Bingyang Wu and Xinming Wei and Yuliang Liu and Xin Jin},
  year={2026},
  eprint={2603.28101},
  archivePrefix={arXiv},
  primaryClass={cs.LG},
  url={https://arxiv.org/abs/2603.28101}, 
}

@misc{zhai2026toolcaching,
  title={ToolCaching: Towards Efficient Caching for LLM Tool-calling}, 
  author={Yi Zhai and Dian Shen and Junzhou Luo and Bin Yang},
  year={2026},
  eprint={2601.15335},
  archivePrefix={arXiv},
  primaryClass={cs.SE},
  url={https://arxiv.org/abs/2601.15335}, 
}

@misc{qwen2025technicalreport,
  title={Qwen3 Technical Report}, 
  author={An Yang and Anfeng Li and Baosong Yang and Beichen Zhang and Binyuan Hui and Bo Zheng and Bowen Yu and Chang Gao and Chengen Huang and Chenxu Lv and Chujie Zheng and Dayiheng Liu and Fan Zhou and Fei Huang and Feng Hu and Hao Ge and Haoran Wei and Huan Lin and Jialong Tang and Jian Yang and Jianhong Tu and Jianwei Zhang and Jianxin Yang and Jiaxi Yang and Jing Zhou and Jingren Zhou and Junyang Lin and Kai Dang and Keqin Bao and Kexin Yang and Le Yu and Lianghao Deng and Mei Li and Mingfeng Xue and Mingze Li and Pei Zhang and Peng Wang and Qin Zhu and Rui Men and Ruize Gao and Shixuan Liu and Shuang Luo and Tianhao Li and Tianyi Tang and Wenbiao Yin and Xingzhang Ren and Xinyu Wang and Xinyu Zhang and Xuancheng Ren and Yang Fan and Yang Su and Yichang Zhang and Yinger Zhang and Yu Wan and Yuqiong Liu and Zekun Wang and Zeyu Cui and Zhenru Zhang and Zhipeng Zhou and Zihan Qiu},
  year={2025},
  eprint={2505.09388},
  archivePrefix={arXiv},
  primaryClass={cs.CL},
  url={https://arxiv.org/abs/2505.09388}
}

@inproceedings{chen2026browsecompplus,
    title = "{B}rowse{C}omp-Plus: A Fair and Disentangled Evaluation Benchmark for Deep Search Agents",
    author = "Chen, Zijian  and
      Ma, Xueguang  and
      Zhuang, Shengyao  and
      Nie, Ping  and
      Zou, Kai  and
      Sharifymoghaddam, Sahel  and
      Liu, Andrew  and
      Green, Joshua  and
      Patel, Kshama  and
      Meng, Ruoxi  and
      Su, Mingyi  and
      Li, Yanxi  and
      Hong, Haoran  and
      Shi, Xinyu  and
      Liu, Xuye  and
      Oyarhoseini, Hosna  and
      Thakur, Nandan  and
      Zhang, Crystina  and
      Gao, Luyu  and
      Chen, Wenhu  and
      Lin, Jimmy",
    editor = "Liakata, Maria  and
      Moreira, Viviane P.  and
      Zhang, Jiajun  and
      Jurgens, David",
    booktitle = "Proceedings of the 64th Annual Meeting of the {A}ssociation for {C}omputational {L}inguistics (Volume 1: Long Papers)",
    month = jul,
    year = "2026",
    address = "San Diego, California, United States",
    publisher = "Association for Computational Linguistics",
    url = "https://aclanthology.org/2026.acl-long.1023/",
    doi = "10.18653/v1/2026.acl-long.1023",
    pages = "22349--22370",
    ISBN = "979-8-89176-390-6"
}

@inproceedings{liu2025skyrlsql,
  author    = {Shu Liu and Alan Zhu and Sumanth Hegde and Shiyi Cao and Shuo Yuan and Samion Suwito and Tyler Griggs and Matei Zaharia and Joseph E. Gonzalez and Ion Stoica},
  title     = {{SkyRL-SQL}: Multi-turn {SQL} Data Agents via {RL}},
  booktitle = {NeurIPS 2025 Workshop on Multi-Turn Interactions in Large Language Models},
  year      = {2025},
  url       = {https://openreview.net/forum?id=VNPGUGbC1p}
}

@inproceedings{trivedi2024appworld,
    title = "{A}pp{W}orld: A Controllable World of Apps and People for Benchmarking Interactive Coding Agents",
    author = "Trivedi, Harsh  and
      Khot, Tushar  and
      Hartmann, Mareike  and
      Manku, Ruskin  and
      Dong, Vinty  and
      Li, Edward  and
      Gupta, Shashank  and
      Sabharwal, Ashish  and
      Balasubramanian, Niranjan",
    editor = "Ku, Lun-Wei  and
      Martins, Andre  and
      Srikumar, Vivek",
    booktitle = "Proceedings of the 62nd Annual Meeting of the {A}ssociation for {C}omputational {L}inguistics (Volume 1: Long Papers)",
    month = aug,
    year = "2024",
    address = "Bangkok, Thailand",
    publisher = "Association for Computational Linguistics",
    url = "https://aclanthology.org/2024.acl-long.850/",
    doi = "10.18653/v1/2024.acl-long.850",
    pages = "16022--16076"
}

@article{Xu_2026,
  title = {The evolution of tool use in LLM agents: from single-tool call to multi-tool orchestration},
  ISSN = {1573-7462},
  url = {http://dx.doi.org/10.1007/s10462-026-11700-9},
  DOI = {10.1007/s10462-026-11700-9},
  journal = {Artificial Intelligence Review},
  publisher = {Springer Science and Business Media LLC},
  author = {Xu, Haoyuan and Li, Chang and Ma, Xinyan and Ou, Xianhao and Zhang, Zihan and He, Tao and Liu, Xiangyu and Wang, Zixiang and Liang, Jiafeng and Chu, Zheng and Liu, Runxuan and Mu, Rongchuan and Tu, Dandan and Liu, Ming and Qin, Bing},
  year = {2026},
  month = Oct
}


\end{document}